\pdfoutput=1
\documentclass[11pt]{article}

\usepackage[preprint]{acl}
\usepackage{times}
\usepackage{latexsym}
\usepackage[T1]{fontenc}
\usepackage[utf8]{inputenc}
\usepackage{microtype}
\usepackage{fontawesome5}
\usepackage{graphicx}
\usepackage{booktabs}
\usepackage{array}
\usepackage{amsmath}
\usepackage{amssymb}
\usepackage[table]{xcolor}
\usepackage{tikz}
\usetikzlibrary{positioning,arrows.meta,fit,backgrounds,calc}
\usepackage{listings}
\usepackage[most]{tcolorbox}


\newcommand{\bench}{LESBench}

\definecolor{paramc}{HTML}{2A78D6}
\definecolor{goldc}{HTML}{EB6834}
\definecolor{eicc}{HTML}{1BAF7A}
\definecolor{regradec}{HTML}{EDA100}
\colorlet{paramtint}{paramc!13}
\colorlet{goldtint}{goldc!13}
\colorlet{eictint}{eicc!14}
\colorlet{regradetint}{regradec!16}
\colorlet{neutraltint}{black!5}

\newtcblisting{promptbox}[2][gray]{
  listing only, breakable, enhanced,
  colback=#1!4, colframe=#1, boxrule=0.5pt, arc=2pt,
  left=3pt, right=3pt, top=2pt, bottom=2pt,
  title={\small\sffamily\bfseries #2}, coltitle=black, colbacktitle=#1!18,
  listing options={basicstyle=\ttfamily\scriptsize, breaklines=true, columns=fullflexible,
                   keepspaces=true, showstringspaces=false, breakindent=0pt}
}

\title{
\bench: Can Language Models Reliably Update Evidence Certainty in Living Evidence Synthesis?
}

\author{
  \textbf{Joytun Tonny\textsuperscript{1}},
  \textbf{Sajidur Rahman\textsuperscript{2}},
  \textbf{Md. Faiyaz Abdullah Sayeedi\textsuperscript{3}},
  \textbf{Saddam Mukta\textsuperscript{4}},\\
  \textbf{Md Adnan Arefeen\textsuperscript{5}},
  \textbf{Farig Sadeque\textsuperscript{3}},
  \textbf{Swakkhar Shatabda\textsuperscript{3$\clubsuit$}}
  \\[6pt]
  \textsuperscript{1}United International University \quad
  \textsuperscript{2}Independent University Bangladesh \quad
  \textsuperscript{3}BRAC University \\
  \textsuperscript{4}LUT University \quad
  \textsuperscript{5}North South University
  \\[6pt]
  \href{https://github.com/joytun-tonny/LESBench}{\faGithub\ GitHub/LESBench}
}

\hypersetup{pdftitle={LESBench: Can Language Models Reliably Update Evidence Certainty in Living Evidence Synthesis?}, pdfauthor={Joytun Tonny, Sajidur Rahman, Md. Faiyaz Abdullah Sayeedi, Saddam Mukta, Md Adnan Arefeen, Farig Sadeque, Swakkhar Shatabda}}
\begin{document}
\maketitle

\begin{abstract}
{\renewcommand{\thefootnote}{}\footnotemark\footnotetext{\raggedright$^{\clubsuit}$Correspondence: \href{mailto:swakkhar.shatabda@bracu.ac.bd}{swakkhar.shatabda@bracu.ac.bd}}}
Living systematic reviews are updated as new trials appear. At each update, reviewers decide for every outcome whether its GRADE certainty rating (a judgment of how much confidence the evidence supports) should change, and why. This step is done by hand, and existing benchmarks do not test it. We introduce \textbf{\bench} (Living Evidence Synthesis Benchmark), built from the full version histories of ten Cochrane reviews and checked against the official PDFs. It contains 176 version-to-version outcome transitions and 1,409 questions in five task categories, from rating lookup to change explanation and abstention. Ratings rarely move (27\% of transitions), and when they do, they do not follow the volume of evidence: 18 of the 22 downgrades happen while the number of studies grows. We evaluate four LLMs, three runs each, in four settings that differ only in the context given before each question, on the 967 questions all four settings share. Given the published rating, models answer 99.9\% of questions correctly. Given the prior rating and the new trial reports (the real update task), they reach 52.0\%, below simply copying the prior rating (59.0\%), and they often abstain where a rating can be derived. A fourth setting adds the updated pooled estimate and a rating derived from it by GRADE rules, with a three-model vote where the rules cannot decide. Accuracy rises to 60.8\%, what that rating alone scores (60.0\%): the models answer correctly 97.4\% of the time when it is right and 2.6\% when it is wrong. Updating certainty from new evidence remains an open problem. 

\end{abstract}

\section{Introduction}
\label{sec:intro}

A systematic review gathers every trial that addresses one clinical question and pools their results. A \emph{living} systematic review (LSR) keeps that review current: it is searched for new trials continually and re-analysed when they arrive, instead of being redone from scratch every few years \citep{elliott2017lsr1}. Automation already supports much of this cycle, from surveillance of new trials \citep{marshall2023pilot} and screening \citep{cao2025ottosr} to re-running the
meta-analysis \citep{thomas2017lsr2,simmonds2017lsr3}. The step that drives a Cochrane editorial decision comes after these: for each outcome, has the \textbf{GRADE certainty rating} (Grading of Recommendations, Assessment, Development and
Evaluation) of the evidence changed, and if so, why \citep{cochrane2019lsrguidance,butler2024optimizing}? GRADE rates how much confidence the pooled evidence for one outcome supports, on four levels from High to Very low; the rating is a judgment that review authors make and justify, not a computed score. This step, still done by hand, is the one this paper targets.

The question is hard for a language model because the new rating is not written anywhere it can read. The model has to derive it from the prior rating, the reasons the review gave for it, and the new evidence, and real reviews make this easy to get wrong in two ways. First, most re-assessments keep the rating: in our ten reviews, 128 of the 176 transitions carry it forward, so ``nothing changed'' is a strong default. Second, when the rating does move, it does not follow the amount of new evidence: 18 of the 22 downgrades happen while the number of studies is
\emph{rising} (Section~\ref{sec:benchmark}). A model has to recognise when to keep a rating, when to change it, and when the evidence does not yet support any rating.

Existing benchmarks do not test this step (Table~\ref{tab:benchmarks}). Those built on
systematic reviews ask for a conclusion from a single snapshot of a review
\citep{polzak2025medevidence,ha2026medmeta}, test closed-book recall of how a review's verdict changed \citep{vladika2025factsfade}, or target finding the studies for an update
\citep{alharbi2019dataset}. None asks for the GRADE rating or the reason it changed. Time-sensitive QA benchmarks span versions \citep{zhang-choi-2021-situatedqa,sobhani2026tide}, but their answers are stated in a source and only have to be found. \bench{} is the only benchmark in Table~\ref{tab:benchmarks} whose answer must be derived from evidence across versions, and the only one that also asks for the rating, the reason and whether any rating is supported at all. The prior
rating in the prompt also acts as a competing belief, as in work on knowledge conflicts
\citep{longpre-etal-2021-entity,xie2024adaptive} (full related work in Appendix~\ref{app:related}).

\begin{table}[t]
\centering
\footnotesize
\setlength{\tabcolsep}{2pt}
\resizebox{\columnwidth}{!}{%
\begin{tabular}{llccccc}
\toprule
\textbf{Benchmark} & \textbf{Unit} & \textbf{Ver.} & \textbf{Der.} & \textbf{GRADE} & \textbf{Why} & \textbf{None} \\
\midrule
\multicolumn{7}{l}{\textit{Evidence synthesis}} \\
MedEvidence & outcome concl. & $\times$ & \checkmark & $\circ$ & $\times$ & \checkmark \\
MedMeta & MA conclusion & $\times$ & \checkmark & $\times$ & $\times$ & $\times$ \\
CochraneForest & study evidence & $\times$ & $\times$ & $\times$ & $\times$ & $\times$ \\
Facts Fade Fast & review verdict & \checkmark & $\times$ & $\times$ & $\times$ & \checkmark \\
Review Updates & incl. studies & \checkmark & $\times$ & $\times$ & $\times$ & $\times$ \\
\midrule
\multicolumn{7}{l}{\textit{Time-sensitive QA}} \\
SituatedQA & fact at a date & \checkmark & $\times$ & $\times$ & $\times$ & $\times$ \\
FreshQA & current fact & $\times$ & $\times$ & $\times$ & $\times$ & \checkmark \\
TIDE & rule in force & \checkmark & $\times$ & $\times$ & \checkmark & $\times$ \\
\midrule
\rowcolor{neutraltint}\textbf{\bench{}} & outcome tier & \checkmark & \checkmark & \checkmark & \checkmark & \checkmark \\
\bottomrule
\end{tabular}}
\caption{\label{tab:benchmarks} Benchmarks closest to \bench{}: MedEvidence
\citep{polzak2025medevidence}, MedMeta \citep{ha2026medmeta}, CochraneForest
\citep{pronesti2025cochraneforest}, Facts Fade Fast \citep{vladika2025factsfade}, the Review
Updates dataset \citep{alharbi2019dataset}, SituatedQA \citep{zhang-choi-2021-situatedqa}, FreshQA
\citep{vu-etal-2024-freshllms} and TIDE \citep{sobhani2026tide}. \textbf{Unit}: what the ground
truth is (MA: meta-analysis). \textbf{Ver.}: it spans several dated versions of the same source.
\textbf{Der.}: the answer is a judgment the model must derive from evidence, not a value stated in,
read from or recalled from a source. \textbf{GRADE}: it includes GRADE certainty ($\circ$: kept as
metadata where the review states it, not asked for). \textbf{Why}: it includes the stated reason
for a change. \textbf{None}: some items have no valid answer (insufficient evidence, or a false
premise).}
\end{table}

\begin{figure*}[t]
\centering
\includegraphics[width=\textwidth]{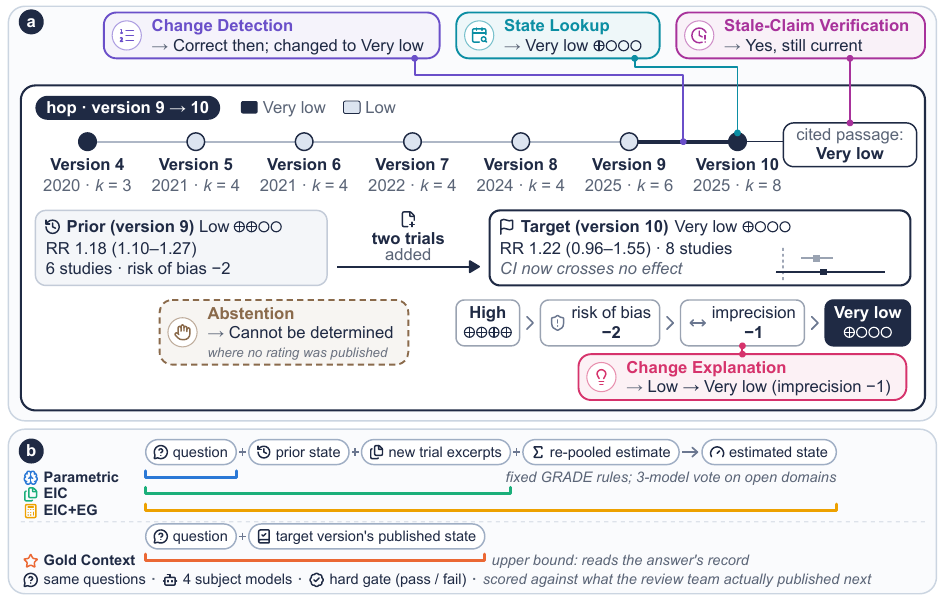}
\caption{\label{fig:overview} Overview of \bench. \textbf{(a)}~A real outcome thread. Version $n$ is the review's $n$-th published version, $k$ the number of studies pooled for the outcome at that version, and RR the pooled risk ratio with its 95\% CI; a \emph{hop} is one outcome followed from one version to the next. On the version 9$\to$10 hop, two trials are added and the tier falls from Low to Very low through one more imprecision downgrade. Each task category asks about a different part of the hop (the Change Detection and Abstention examples are illustrative; Abstention is asked where a version of the review published no rating for the outcome). \textbf{(b)}~What each setting gives the model before the question.}
\end{figure*}

We introduce \bench{}
(Figure~\ref{fig:overview}), 1,409 questions in five task categories about how
GRADE ratings change across review versions, and test four LLMs in four settings that differ only in what the model is given before the question: no context, so it answers from what it learned in training (Parametric); the published rating at the new version (Gold Context); what a review team starts from at an update, the prior rating and the new trial reports (Evidence-Increment Context, EIC); and EIC plus the updated pooled estimate and a rating derived from it by GRADE rules (EIC + Estimated GRADE, EIC+EG), which we evaluate as a reference setting, not as a proposed method. Given the published
rating, the models answer 99.9\% of questions correctly. Given EIC, they answer 52.0\%, below simply copying the prior rating (59.0\%), and on ratings that really changed they are right in only 19.4\% of cases. EIC+EG raises accuracy to 60.8\%, but the models follow its rating, right or wrong.

In summary, our contributions are as follows:
\begin{itemize}
\item \bench{}, to our knowledge the first benchmark for revising GRADE certainty across the versions of living reviews: 176 real outcome transitions from ten Cochrane reviews in ten clinical areas, from smoking cessation and transfusion to COVID-19 and dementia care, with every rating, effect estimate and downgrade reason transcribed from the official PDFs.
\item An evaluation of four LLMs, three runs each, in four settings that give the model different information, from none at all to the published rating itself. Comparing the settings shows that the difficulty lies in deriving the new rating from evidence, not in reading it, and simple baselines such as copying the prior rating show how far the models get beyond guessing.

\item A failure analysis showing that models abstain in the wrong places, naming a rating when none exists and giving up when one can be derived, repeat the prior rating after it has changed, and copy a supplied rating even when it is wrong.
\end{itemize}
The benchmark, model outputs and code are available at \url{https://github.com/joytun-tonny/LESBench}.

\section{The \bench{} Benchmark}
\label{sec:benchmark}

\subsection{Task definition}
\label{sec:taskdef}
\paragraph{GRADE in brief.} GRADE \citep{guyatt2011grade1} rates how much confidence the evidence
for one outcome supports, as one of four certainty \emph{tiers}: High, Moderate, Low or Very low.
Evidence from randomised trials starts at High and is downgraded by one or two levels for each of
five concerns: risk of bias in the trials, inconsistency between them, indirectness (the trials
differ from the question asked), imprecision (a wide or uncertain pooled estimate), and publication
bias. A Cochrane review reports each outcome's tier, its pooled effect estimate and the reason for
every downgrade in a \emph{Summary of Findings} table, and a living review revises that table at
each update.

\paragraph{Threads, states and transitions.} We write the tier as
$\tau \in \{\textsc{vl}, \textsc{l}, \textsc{m}, \textsc{h}\}$ (Very Low, Low, Moderate, High) and, following TIDE's evolving concept threads \citep{sobhani2026tide}, call one comparison and one outcome followed across the versions of a review an \emph{outcome thread} $\theta$. For example, nicotine e-cigarettes versus nicotine replacement therapy, for smoking cessation at six months or longer, from pub2 to pub11. Appendix~\ref{app:threads}
gives the 223 threads by review.
Versions are numbered in publication order; version 10 is the one Cochrane labels pub10, the suffix of its DOI, and the items and prompts in the appendix keep these pub labels. At each published version $v$ where the thread appears, its \emph{state} is $S_\theta(v) = (\tau, \hat{e}, k, N, R)$: the tier $\tau$; the pooled effect estimate $\hat{e}$ (e.g., a risk ratio) with its 95\% CI; the number of studies $k$ and of
participants $N$ pooled for the outcome; and $R$, the review's stated reasons for each downgrade. A \emph{transition} is an adjacent pair $(v_i, v_{i+1})$ on one thread with a Summary of Findings row at both versions, and its \emph{increment} $\Delta_i$ is the set of studies added to and removed from the thread between the two versions. A \emph{hop} is an outcome at the version a
question concerns together with its preceding version, so it is either a transition or the outcome's first appearance. The task \bench{} isolates is the step a review team performs at each transition. Given the state at $v_i$ and the increment $\Delta_i$, the model must give the new tier $\tau(v_{i+1})$, say whether
it went up, went down, or stayed the same, explain why in the review's own terms, and say so when no tier can be determined. We score the tier and whether it changed, and score the explanation separately (Section~\ref{sec:setup}).

Every item is a triple $(q, a^{*}, G)$: a question, its gold answer, and a grounding set $G$ of
versions of one thread. The gold answer is a function of $\{S_\theta(v) : v \in G\}$ alone, so every
item is answerable from the published record alone, though not always from what a given setting
supplies.

\subsection{Source reviews and state extraction}
\bench{} uses the complete published version histories of ten Cochrane reviews
(Appendix~\ref{app:threads}): e-cigarettes for smoking cessation \citep{lindson2026ecig},
transfusion thresholds \citep{carson2025transfusion}, exercise for depression
\citep{clegg2026exercise}, convalescent plasma for COVID-19
\citep{iannizzi2026plasma}, neoadjuvant chemotherapy for ovarian cancer
\citep{elderfield2026ovarian}, erythropoiesis-stimulating agents in preterm infants
\citep{anarna2026esa}, catheter removal \citep{charles2026catheters},
cardiac rehabilitation uptake \citep{long2026cardiacrehab}, swallowing therapy after
stroke \citep{wilkinson2026dysphagia} and music therapy for dementia
\citep{vandersteen2025music}. Each has at least two versions with GRADE ratings and rests on randomised trials, and they
differ in clinical area, intervention, effect measure and update rate, from ten GRADE-rated versions
in twelve years to two versions thirteen years apart (Table~\ref{tab:stats}). Every state field was
transcribed from the official Cochrane PDF of each version (for the seven added reviews, also checked by hand), from its Summary of Findings tables
and footnotes; a downgrade is recorded under a GRADE domain only where a footnote states it. Where a
source contradicts itself, the values are recorded as printed and flagged rather than reconciled.

\begin{table}[t]
\centering
\small
\setlength{\tabcolsep}{3.2pt}
\begin{tabular}{lrrrrrr}
\toprule
\textbf{Review} & \textbf{Ver.} & \textbf{Thr.} & \textbf{Trans.} & \textbf{Up} & \textbf{Down} & \textbf{Items} \\
\midrule
E-cigarettes & 10 & 9 & 67 & 8 & 2 & 351 \\
Transfusion & 3 & 16 & 14 & 3 & 2 & 110 \\
Exercise & 2 & 29 & 9 & 0 & 5 & 110 \\
Conv.\ plasma & 4 & 26 & 29 & 4 & 3 & 245 \\
Ovarian cancer & 5 & 10 & 20 & 3 & 1 & 135 \\
Preterm ESA & 3 & 15 & 4 & 0 & 1 & 87 \\
Catheters & 5 & 10 & 15 & 0 & 8 & 96 \\
Cardiac rehab. & 2 & 5 & 3 & 1 & 0 & 23 \\
Dysphagia & 2 & 62 & 0 & 0 & 0 & 107 \\
Dementia & 3 & 41 & 15 & 7 & 0 & 145 \\
\midrule
\rowcolor{neutraltint}\textbf{Total} & 39 & 223 & 176 & 26 & 22 & 1,409 \\
\bottomrule
\end{tabular}

\caption{\label{tab:stats} Benchmark statistics per source review. Ver.: versions with GRADE
Summary of Findings tables; Thr.: outcome threads; Trans.: transitions; Up/Down: transitions whose
tier rises or falls. Titles and Cochrane IDs are in Appendix~\ref{app:threads}.}
\end{table}

\begin{figure}[t]
\centering
\includegraphics[width=\columnwidth]{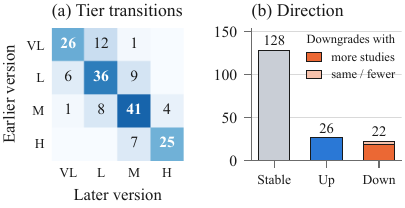}
\caption{\label{fig:transitions} The 176 transitions, all with a stated tier on both sides.
\textbf{(a)}~Earlier versus later tier (VL: very low, L: low, M: moderate, H: high); the diagonal
is a tier carried forward. \textbf{(b)}~Direction of change, with downgrades split by whether the
study count rose.}
\end{figure}

\paragraph{What the transitions look like.}
Of the 176 transitions, all with a tier on both sides, 128 (73\%) carry the tier forward, 26 upgrade and 22 downgrade (Figure~\ref{fig:transitions}). Eighteen of the 22 downgrades occur while the number of contributing studies rises. Five, all of the exercise review's downgrades, come from its single update in 13 years, which judged risk of bias and imprecision against newly stated
minimal-important-difference thresholds (the smallest effect that matters to patients). There, the tiers changed because the way the evidence was assessed changed, not because new trials arrived. An outcome split, merged or replaced between versions starts new threads, so no change is counted; one whose population or definition only narrows or widens is kept, labelled, and noted in the EIC context (14 transitions).

\subsection{Item construction}
All 1,409 items were generated by one set of deterministic templates, the same for every review, that read the verified state
records programmatically, so no fact in a question or answer was retyped or recalled by a model. The item design follows TIDE \citep{sobhani2026tide}, a benchmark of evolving legal documents. Every item belongs to one of five task categories, as
follows (one example each in Appendix~\ref{app:examples}). Each template takes one or more versions of a thread (the item's grounding set $G$), fills a fixed
question wording with values from their records, and computes the gold answer from the same records. Every tier question offers ``cannot be determined'' besides the four GRADE tiers, so its presence gives nothing away. Multiple-choice options are rotated by a fixed rule, spreading the correct option across positions (A 83, B 79, C 73, D 67, E 59 of 361).
A statement to verify is a sentence built from the record, in which the tier is either kept or replaced by a different one; 211 of the 417 such statements are accurate and 206 altered. Ordering items shuffle three or four dated updates from one thread.

\paragraph{State Lookup (508 items)} asks for the tier at a named version or date:
directly, inside a short scenario (which rating should a briefing cite), or relative to a given date
(``one year and eight months later''). It tests whether a model can give the state at a point in
time.

\paragraph{Change Detection (108)} asks whether a tier stated at one snapshot still held at a later one,
or asks for undated updates to a finding to be put in chronological order. It tests whether a model
tracks a finding across versions instead of reading one.

\paragraph{Change Explanation (176)} asks, for every transition, whether the tier changed between the two
versions, the tier at the later one, and the GRADE domain(s) responsible, in the review's own terms;
48 of the 176 concern a real tier change.

\paragraph{Stale-Claim Verification (529)} gives a claim about the evidence, either a passage citing a
possibly outdated tier or a statement in which the tier may have been altered, and asks whether it
is still current or accurate and, if not, what is correct.

\paragraph{Abstention (88)} asks for a tier where the review itself published none at that version:
the outcome had no GRADE tier yet, its row carries no rating, or it was dropped from the Summary of
Findings tables. These items use the State Lookup wording and differ only in the gold answer,
``cannot be determined'', which is the same in every setting.

\paragraph{Quality control.}
A structural validator checks option sets, answer positions, event order and grounding dates, and
that no task type has a constant answer beating chance by more than ten points (Change Explanation
keeps its natural mix and is also reported as balanced accuracy). It finds no errors, and every gold
answer passes the scorer. Fifty-four trials that appear under two citation labels across versions
are shown in the EIC context as already included, not as new.

\section{Evaluation Protocol}
\label{sec:setup}

\subsection{Knowledge-access settings}
Parametric and Gold Context are evaluated on all 1,409 items, EIC and EIC+EG on the 1,302 items of
nine reviews: the tenth, on swallowing therapy, has a single update, a full restructure that adds
140 studies. The four settings are compared on the 967 of these items whose added studies all have a
trial report, which ask about 339 hops (Section~\ref{sec:taskdef}). Every setting asks the same
question with the same response format (Appendix~\ref{app:prompts}) and tells the model to say so if
the answer cannot be determined; only the context before it differs.
\textbf{Parametric} gives no context.
\textbf{Gold Context} gives the published states the answer is computed from,
$\{S_\theta(v) : v \in G\}$, and so bounds what is achievable once the right evidence is in hand.
\textbf{EIC} (evidence-increment context) gives what a maintainer starts from: the prior state
$S_\theta(v_i)$, with its tier and stated downgrade reasons, the studies it rested on, and excerpts of
the reports of every study in $\Delta_i$ published by the target version's date. It is mainly a
revision task: 76\% of the 967 items concern an outcome with a prior tier.
\textbf{EIC + Estimated GRADE (EIC+EG)}, a reference setting rather than a proposed method, gives the EIC context plus an estimated tier for $v_{i+1}$ with its per-domain basis, labelled as an estimate. It models the next step of a living review, in which the meta-analysis is re-run (a comparatively mature step; Appendix~\ref{app:related}) and certainty is
re-rated against the new pooled result. Besides the EIC inputs it therefore reads the re-pooled
estimate at $v_{i+1}$ ($\hat{e}$, $k$ and $N$), taken from the review itself, which amounts to an
ideal re-pool. It never reads the target tier or its stated reasons, and the subject model sees only
the estimated tier, its basis and a short trace of the rule that set it, not the target figures.
EIC+EG thus differs from EIC in both the re-pooled estimate and the rules applied to it, and our
comparison does not separate the two.

The estimate is resolved once per hop, before any subject model sees a question. Where the prior
tier and its stated downgrades are on record, EIC+EG reproduces them and revises what the new
estimate changes, chiefly imprecision, using GRADE's default thresholds \citep{guyatt2011grade6}.
Where no prior tier exists, it grades from scratch, starting randomised evidence at High, and it
defers when there is neither a prior tier nor a new study. Domains the rules cannot settle go to
three LLMs and are settled when two of them agree; Appendix~\ref{app:regrade} gives the full rules.
The rules use GRADE's published defaults and fit no parameter to the data. Several were added after
inspecting an earlier version's errors on the first three reviews, and the rules were then frozen
before the seven added reviews were built, so EIC+EG's scores are held-out only on those seven.

\subsection{Answerability}
\label{sec:answerability}
Whether a setting's inputs suffice is a label separate from the gold answer, computed from the
inputs only. For EIC and EIC+EG an item is \emph{inputs-complete} when it asks only about the hop's
two versions, both have the rows it needs, the study list is known, and every added study's excerpt
contains numeric data for the outcome; 645 of the 1,302 EIC items are. We also report accuracy on
these items and an \emph{answerability-credited} score that counts ``cannot be determined'' as
correct where the inputs are not complete.

\subsection{Models and inference}
Four subject models answer every item: GPT-5-mini \citep{openai2025gpt5} and Claude Haiku 4.5
\citep{anthropic2025haiku45} (proprietary), and DeepSeek-V3.1 \citep{deepseek2024v3} and
Qwen3-235B-A22B-2507 \citep{qwen2025qwen3} (open-weight), queried through OpenRouter with at most
1,200 output tokens, three runs per item, at temperature 0 (GPT-5-mini accepts only its fixed
default). Reasoning is switched off for the two open-weight models and set to minimal for
GPT-5-mini; every recorded answer has zero reasoning tokens. Gemini 3 Flash (preview), Kimi K2.5 and
GLM-4.6, none of them a subject model, cast EIC+EG's domain votes, once each at temperature 0. A
response that came back empty, as fragments or as a looping phrase was asked again, up to three
times. The output cap rarely binds: in each setting at most two responses come within 50 tokens of
it, and at most five give no final-answer line.

\subsection{Evaluation metric}
Every response ends with a \textsc{final answer} line, and a deterministic \emph{hard gate} marks it
as passing or failing, against the same published gold in every setting. We report \emph{accuracy}:
the percentage of responses that pass, pooled over the four models unless a model is named. The gate
depends on the form of the answer:

\begin{itemize}
\setlength{\itemsep}{1pt}\setlength{\parskip}{0pt}
\item \textbf{Option or order.} The answer must be the correct option or the exact ordering.
\item \textbf{Tier.} A free-text answer must name the correct tier, or ``cannot be determined''
  where that is the answer, name no tier that was never true at any version the item concerns, and
  not hedge (``Moderate or High'' fails); abstaining where a tier is the answer fails.
\item \textbf{Verdict.} A statement check needs the right \textsc{accurate}/\textsc{inaccurate}
  verdict; a stale-claim answer needs the right current/stale verdict and, if stale, the correct
  tier; a Change Explanation answer needs the right changed/unchanged verdict and the tier at the
  later version (a bare ``Yes'' or ``No'' fails).
\end{itemize}
The GRADE domains a Change Explanation answer names are scored separately as \emph{reason accuracy}:
on the 32 changed transitions whose review states per-domain levels at both versions, the named set
must equal the set of domains whose level changed. The scorer passes all gold answers and 107
adversarial unit cases covering every rule.

\subsection{Statistical analysis and reference baselines}
The twelve responses to one item (four models, three runs) share a question, and items on one hop
share a context, so they are not independent. We report 95\% percentile bootstrap intervals (10,000
resamples) that resample items with all of an item's responses kept together, and differences between
settings paired by item, model and run. For the overall comparisons we also resample the 339 hops and
the 136 outcome threads with all their items kept together. Three model-free references are scored by
the same gate: \emph{chance}, the expected score of a uniform random answer; \emph{majority}, per task
type the constant answer that scores best, an upper bound on any fixed answer; and a \emph{prior-tier}
heuristic that uses only the EIC context, answering every tier question with the preceding version's
tier (``cannot be determined'' where there is none), every did-it-change question with ``no'' and
every is-it-still-current question with ``yes'', and taking the chance score for orderings. The same
heuristic answering from EIC+EG's resolved tier instead of the prior one measures how far that tier
alone goes.

\section{Results}
\label{sec:results}

\begin{table*}[t]
\centering
\small
\setlength{\tabcolsep}{8pt}
\begin{tabular}{lccccc}
\toprule
 & \multicolumn{2}{c}{\textsc{Proprietary}} & \multicolumn{2}{c}{\textsc{Open-weight}} & \\
\cmidrule(lr){2-3}\cmidrule(lr){4-5}
\textbf{Task category} & \textbf{GPT-5-mini} & \textbf{Claude Haiku 4.5} & \textbf{DeepSeek-V3.1} & \textbf{Qwen3-235B} & \textbf{All models} \\
\midrule
\rowcolor{paramtint}\multicolumn{6}{c}{\textbf{Parametric}} \\
State Lookup & 17.5 & 7.2 & \underline{28.2} & \textbf{34.2} & 21.8 \\
Change Detection & 10.8 & 1.3 & \textbf{26.0} & \underline{20.3} & 14.6 \\
Change Explanation & 0.7 & 0.0 & \textbf{18.6} & \underline{16.2} & 8.9 \\
Stale-Claim Verification & 15.8 & \underline{30.1} & \textbf{30.6} & 29.0 & 26.4 \\
Abstention & \underline{47.2} & \textbf{61.5} & 22.6 & 15.9 & 36.8 \\
\rowcolor{paramtint}\textbf{Overall} & 16.0 & 17.4 & \underline{27.1} & \textbf{27.5} & \textbf{22.0} \\
\rowcolor{eictint}\multicolumn{6}{c}{\textbf{EIC}} \\
State Lookup & \textbf{59.9} & 36.6 & 42.9 & \underline{44.0} & 45.9 \\
Change Detection & 46.3 & 50.6 & \textbf{55.4} & \underline{53.2} & 51.4 \\
Change Explanation & \textbf{73.4} & 51.4 & 68.1 & \underline{68.4} & 65.3 \\
Stale-Claim Verification & \textbf{61.3} & 40.1 & 47.8 & \underline{56.9} & 51.5 \\
Abstention & 56.4 & \textbf{61.5} & \underline{60.5} & 57.9 & 59.1 \\
\rowcolor{eictint}\textbf{Overall} & \textbf{61.0} & 42.7 & 50.4 & \underline{53.7} & \textbf{52.0} \\
\rowcolor{regradetint}\multicolumn{6}{c}{\textbf{EIC+EG}} \\
State Lookup & \textbf{61.5} & 55.0 & 58.4 & \underline{58.8} & 58.4 \\
Change Detection & \underline{65.8} & 64.1 & \textbf{69.7} & \underline{65.8} & 66.3 \\
Change Explanation & \underline{68.1} & \underline{68.1} & \textbf{69.1} & \underline{68.1} & 68.4 \\
Stale-Claim Verification & \textbf{58.7} & 57.1 & \underline{58.6} & 58.2 & 58.2 \\
Abstention & 60.5 & \textbf{69.2} & 63.6 & \underline{68.2} & 65.4 \\
\rowcolor{regradetint}\textbf{Overall} & \textbf{61.7} & 59.3 & \underline{61.3} & 61.1 & \textbf{60.8} \\
\bottomrule
\end{tabular}

\caption{\label{tab:main} Hard-gate accuracy (\%) of Parametric, EIC and EIC+EG by subject model and task category on the 967 items all four settings share, mean over three runs. \textbf{Overall} is accuracy over all 967 items, so larger categories count for more; it is not the mean of the five category rows.
\textbf{All models} pools the four models, which answer the same items. Bold and underline mark the best and second-best model per row. Gold Context, at 99.7\% or more for every model, is reported in the text and per category in Table~\ref{tab:references}.}

\end{table*}

On the 967 items all four settings share (Table~\ref{tab:main}), Gold Context reaches 99.9\% (95\% CI 99.8--99.9), EIC+EG 60.8\% (57.8--63.8), EIC 52.0\% (49.3--54.6) and Parametric 22.0\% (20.4--23.6); over all 1,409 items, Parametric scores 22.8\% and Gold Context 99.8\%. Chance scores 21.3\%, the best constant answer per task type 34.0\% and the prior-tier heuristic 59.0\%. Every overall difference between two settings excludes zero, also when the 339 hops or the 136 outcome threads are resampled (Table~\ref{tab:clustered}). A temporal contamination check finds no sign that no-context accuracy comes from memorised answers
(Appendix~\ref{app:contamination}).

\paragraph{Finding 1: reading the state is easy; deriving it is not.}
Gold Context stays at or above 99.8\% in every category, and its four models score 100.0\% (GPT-5-mini), 99.9\% (Claude Haiku 4.5, Qwen3-235B) and 99.7\% (DeepSeek-V3.1): once the target state is in the prompt, the task is reading comprehension. Without it, the models score 22.0\%, below the best constant answer. EIC is 47.9 points below Gold Context (42.9--52.7 resampling hops) and 30.0 above Parametric (24.9--35.1), but 7.0 \emph{below} the
prior-tier heuristic ($-10.9$ to $-3.3$), on State Lookup too (45.9\% vs.\ 55.6\%) and on the
inputs-complete items (63.4\% vs.\ 69.8\%). Revising a stated tier is easier than rating from
scratch, but neither is solved: EIC scores 58.0\% on the 738 items with a prior tier and 32.4\% on the
229 without; some changes also come from assessment practice, not new trials
(Section~\ref{sec:benchmark}).

\paragraph{Finding 2: models explain stability, not change.}
On the 102 transitions where the tier held, EIC reaches 81.5\% (Gold Context 100.0\%); on the 36
where it really moved, 19.4\% (Gold Context 99.8\%), a balanced accuracy of 50.5\%, no better than a
constant answer. The new trials help over no context (Parametric 5.3\%; paired difference 14.1
points, 6.7--22.5 resampling hops), but rarely, and the GRADE domains named for a real change are
right in 14.1\% of cases, against 57.4\% under Gold Context. With the prior tier in the prompt,
saying that nothing changed is easy; saying that and how the tier moved is where the evidence has to
be used, and the models do not use it.

\paragraph{Finding 3: models abstain, but not where they should.}
Every tier question offers ``cannot be determined''. With no context (all 1,409 items), models
abstain, but not selectively: Claude Haiku 4.5 abstains on 71.6\% of the 88 items with no published
rating and on 83.9\% of those with one (all but the 23 orderings), GPT-5-mini on 60.2\% and 34.8\%.
Told by the record that no
rating exists (Gold Context), every model abstains on every such item and on at most 0.8\% of the
others: the difficulty is detecting an absence, not willingness to abstain. Given the new trials (EIC,
the 645 inputs-complete items), models abstain on 97.4\% of the items with no published rating but
also on 18.7\% of those with one; where the inputs are not complete and a prior tier exists, 42.5\% of
answers abstain and 48.2\% repeat the prior tier; EIC scores 30.3\% on these items and 67.7\%
answerability-credited. EIC+EG removes most abstentions (2.2\% on the inputs-complete items with a
rating) and repeats the prior tier in 80.0\% of answers where the inputs are not complete and one
exists.

\paragraph{Finding 4: a resolved state helps the weakest models most.}
EIC+EG reaches 60.8\%, 8.9 points above EIC (4.3--13.4 resampling hops), 38.9 above Parametric and
39.0 below Gold Context. It gains over EIC in every category (Table~\ref{tab:main}), most on Change
Detection (66.3\% vs.\ 51.4\%), but not on real tier changes (19.4\% for both). The weaker a model is under EIC, the more it gains
(Figure~\ref{fig:models}, Appendix~\ref{app:results}): Claude Haiku 4.5 rises from 42.7\% by 16.5
points (13.4--19.8), DeepSeek-V3.1 from 50.4\% by 10.8 (8.1--13.5), Qwen3-235B from 53.7\% by 7.4
(4.4--10.4), and GPT-5-mini from 61.0\% by only 0.7, with an interval including zero
($-1.8$ to 3.3). The spread across models narrows from 18.3 points to 2.4. This fits models leaning
on the supplied state, and the baselines agree: EIC+EG's tier used directly as the answer
scores 60.0\%, and the models add 0.9 points (0.1--1.6 resampling hops). EIC+EG is
only 1.9 points above copying the prior tier ($-2.5$ to 6.3).

\begin{figure}[t]
\centering
\includegraphics[width=\columnwidth]{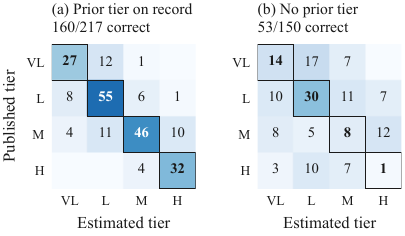}
\caption{\label{fig:hops} EIC+EG's resolved tier against the published tier on the 375 hops with
a published tier, by resolution path; the eight deferred hops are not shown. Outlined diagonal
cells are correct.}
\end{figure}

\paragraph{Finding 5: a confident state is not a correct state.}
Answer-level accuracy hides how often the resolved state itself is wrong, and the answers follow
the state closely. A response passes 97.4\% of the time when EIC+EG's tier for its hop is right
and 2.6\% when it is wrong, and responses resting on a wrong tier make up 95.9\% of EIC+EG's
failures. This is an association across hops, not a controlled test, since hops where the state is
wrong may also be harder in themselves. Of the 375 hops with a published tier, EIC+EG defers on 8
and resolves 367, of which 213 (58.0\%) match it (Figure~\ref{fig:hops}; it defers on 39 of the 65
hops with none). With a prior tier on record, 160 of 217 are correct (73.7\%); with none, only 53 of
150 (35.3\%), with errors leaning towards over-rating (54 too high, 43 too low). Three models agreeing
on a domain-level judgment does not make that judgment right. The same split explains most of the
difference between reviews: EIC+EG scores 78.5\% on the e-cigarette review, where 59 of 68 hops
revise a stated tier, and 45.7\% and 33.8\% on the transfusion and exercise reviews, where 20 of 30
and 29 of 37 are graded from scratch. Its rules, written on these three, do worse on the held-out seven (57.5\% vs.\ 64.7\%).

\paragraph{Finding 6: failure analysis shows that a supplied state trades one error for another.}
The error types of the failing responses (Table~\ref{tab:failures},
Appendix~\ref{app:failures}) show two habits under EIC: models answer ``cannot be determined'' where
a tier exists, the largest error type, and repeat a prior tier after it has changed. EIC+EG breaks the first habit. Over-abstention falls from 2,713 to 370 responses, models give an unpublished tier almost three times as often (431 to 1,256), and when EIC+EG's state is wrong, they copy its tier in 2,144 of 2,172 cases. This also explains Finding 4. Claude Haiku 4.5 and DeepSeek-V3.1,
which gain most, were the heaviest abstainers under EIC (915 and 890 abstentions), while GPT-5-mini
abstained 249 times and gained least. The state helps mainly by giving models a tier to say, one they rarely question.

\section{Discussion and Conclusion}
\label{sec:discussion}

Can language models reliably update evidence certainty in living evidence synthesis? Not yet. Gold
Context shows that the questions are answerable once the state is in the prompt; the difficulty is in
deriving it: given the new trials, models fall below simply keeping the prior rating, most visibly
where the tier really moved, and abstain where a tier can be derived. They also follow whatever state
they are given: even labelled as an estimate, a wrong EIC+EG state becomes a wrong answer in 97 of
100 cases. The reproduce-and-revise path works because it is anchored on reasons
the review already stated, so a deployable system should treat a from-scratch rating as a request
for human assessment rather than an answer. \bench{} makes this step measurable, per outcome and
per version.

\section*{Limitations}

\bench{} is built from ten Cochrane reviews, chosen to differ in clinical area, intervention and effect measure, but ten reviews cannot show how far the results carry to evidence syntheses outside Cochrane. Trial reports could not be obtained for every added study, and reports not in English were not used, so the four settings are compared on the 967 items whose added studies all have a report.

Two design choices make each update easier than in practice. As in \citet{alharbi2019dataset}, the evidence increment is built from the studies the target version cites rather than found by an
independent search, and running the full surveillance step end to end is the natural next step. EIC+EG also reads the re-pooled estimate from the review's own figures, so its gain over EIC combines that estimate with the GRADE rules. Its rules were refined after inspecting errors on the first three reviews, so its score there is best read as a reference point; on the seven added reviews it is held out. Each model answers each item three times at temperature 0, and run-to-run agreement is high but not perfect (71.5\% to 99.9\% of items under Parametric); our intervals resample items, hops and threads, not runs. The answerability labels are computed automatically from the inputs and have not been checked against expert judgment.

\section*{Ethical Considerations}

This work uses only published, publicly available Cochrane systematic review documents and their
cited published trial reports. No patient-level data, protected health information, or non-public
material is used at any stage. All GRADE certainty ratings, effect estimates and stated reasoning
used as benchmark ground truth are transcribed from the reviews' own official published PDFs, not
inferred or fabricated. AI-assisted tools (e.g., Claude, ChatGPT) were used for textual editing of the manuscript. 
All research decisions, data, analyses, and conclusions are the authors' own and were independently reviewed and verified.

\paragraph{Data release and intended use.} We release the items, the transcribed state records, the
model responses with their scores, and the code, with code under the MIT licence and data under
CC BY-NC 4.0. Each item is labelled with its task category and with its answerability per setting. The
release contains no text from the reviews or the trial reports: the reviews' GRADE footnotes are
restated as per-domain downgrade levels, and the trial texts used by the EIC and EIC+EG settings
must be supplied by the user. \bench{} is a research resource for evaluating language models; it
is not intended for, and must not be used to make, clinical or editorial decisions.

\section*{Acknowledgments}
This work was supported by the Research and Development Grant (RDG) of the Improving Computer and Software Engineering Tertiary Education Project (ICSETEP), University Grants Commission of Bangladesh (No.~A-44), financed by the Asian
Development Bank and the Government of the People's Republic of Bangladesh.

\bibliography{references}

\newpage
\clearpage

\appendix

\section{Related Work}
\label{app:related}

\paragraph{Living reviews and where automation already is.}
Automation of LSR maintenance is well developed for surveillance, deduplication, screening and
extraction, and for recomputing a pooled estimate once the study set changes
\citep{marshall2023pilot,bateup2026dedup,cao2025ottosr,simmonds2017lsr3,konstantinidis2026living}.
What remains manual is the update decision and state revision step itself: deciding whether an
outcome's interpretation or certainty has changed, and reporting why
\citep{cochrane2019lsrguidance,garner2016when,akl2024prismalsr,cochrane_revman_datesevents}. This
step is made per outcome and on certainty, not at the review level. Cochrane's own guidance names a
change in GRADE rating or direction of effect as a trigger \citep{cochrane2019lsrguidance}, and
\citet{butler2024optimizing} specify this explicitly for one of the reviews in our benchmark.

\paragraph{Deciding whether an update is needed.}
Whether a review's conclusions will change has been predicted at the review level, from the volume
and type of new evidence \citep{alharbi2026nlp,bashir2019risk,takwoingi2013multicomponent,shekelle2014assessment}.
These systems operate on a coarser unit (the review, not the outcome $\times$ comparison cell) and do
not condition on the certainty grounds already on record. We adopt the outcome-level unit instead.

\paragraph{Updating quantities versus updating certainty.}
Statistical re-pooling as new studies arrive is comparatively mature, though no single living
meta-analysis method is preferred \citep{simmonds2017lsr3,konstantinidis2026living}. Certainty
assessment is different. Automated GRADE tools exist, but they are rule-based, operate on a single
snapshot, and are described by their own authors as still under validation
\citep{sousapinto2026gradeai,santos2026urse}. We are not aware of an evaluated system that revises
GRADE certainty \emph{across} two real versions of the same outcome, conditioned on the certainty
grounds already stated in the prior version, rather than re-rating from a single snapshot.

\paragraph{Systems that propose a next review state.}
The closest prior systems reproduce or update whole reviews end-to-end. \citet{cao2025ottosr}
reproduce and update Cochrane reviews' primary outcome from the protocol and an updated search, and
\citet{knauer2026guideline} draft a guideline's next version conditioned on its prior text. Neither
evaluates a per-outcome certainty revision conditioned on the prior review's own stated downgrade
reasoning, and neither separates a state change caused by new evidence from one caused by a change
in methods or assessment practice. \bench{} does not evaluate end-to-end updating; it isolates this one
step.

\paragraph{Deferral and human oversight.}
Human sign-off is a requirement of the living-review workflow, not a novel feature
\citep{thomas2017lsr2,flemyng2025position,islam2026coslr}. \citet{islam2026coslr} report that a
substantial share of users would trust AI output without checking it, which motivates testing
whether a system recognises when it should defer rather than guess as a capability in its own right.
Questions without an answer are a standard part of QA evaluation \citep{rajpurkar-etal-2018-know},
and abstention in LLMs is now studied as a capability of its own \citep{wen-etal-2025-know}. The
abstention category of \bench{} (Section~\ref{sec:benchmark}) asks for a rating where the review
published none, and every tier question offers ``cannot be determined'', so abstaining where a rating
exists is measured as well.

\paragraph{NLP for clinical trial evidence.}
Language processing for evidence-based medicine has mostly targeted one trial or one set of trials
at a time: extracting populations, interventions and outcomes from trial abstracts
\citep{nye-etal-2018-corpus}, assessing a trial's risk of bias \citep{marshall2016robotreviewer},
inferring from a trial report whether an intervention worked \citep{lehman-etal-2019-inferring},
verifying scientific claims against abstracts \citep{wadden-etal-2020-fact}, and summarising the
studies behind a review \citep{deyoung-etal-2021-ms}. Each reads the evidence as it stands at one
point in time. \bench{} asks what a review's certainty in that evidence becomes when the body of
trials, or the way it is assessed, changes.

\paragraph{Time-sensitive QA and knowledge conflicts.}
Time-sensitive QA benchmarks ask for the answer that holds at a given time
\citep{chen2021timeqa,zhang-choi-2021-situatedqa} or at the present \citep{vu-etal-2024-freshllms},
and TIDE \citep{sobhani2026tide} asks which version of an amended legal text is in force. Their
answers are facts stated in a source. In \bench{} the answer at a new version is a judgment that has
to be derived, and the prior state in the prompt is usually, though not always, still right. This
makes it a controlled case of a known problem: when context conflicts with what a model already
holds, the model can fall back on its prior knowledge \citep{longpre-etal-2021-entity}, especially
when part of the context agrees with it \citep{xie2024adaptive}; \citet{xu-etal-2024-knowledge-conflicts}
survey this behaviour. Here the competing belief is not parametric but the prior tier in the prompt
itself, and Findings~2 and~3 show models holding on to it.

\paragraph{Benchmarks of evolving medical evidence.}
Existing benchmarks that touch LLM reasoning over systematic-review evidence are, to our knowledge,
single-snapshot. \citet{polzak2025medevidence} test whether an LLM's conclusion, given a review's
studies, matches that review's own published conclusion; \citet{ha2026medmeta} (MedMeta) benchmark
synthesising a meta-analysis conclusion from a set of medical studies; and
\citet{pronesti2025cochraneforest} benchmark document-level evidence extraction from biomedical
studies. None gives a model two real versions of the same review and asks what changed and why.
\citet{vladika2025factsfade} test a closer axis, whether LLMs still answer with medical facts that
have since been superseded, but this measures parametric memorisation of outdated knowledge, not
reasoning over an explicit prior state and an evidence delta. The dataset of
\citet{alharbi2019dataset} release real pairs of original and updated Cochrane reviews, with the
studies considered for and included in each, to evaluate study identification for an update. The
dataset does not record how a review's findings changed, and carries no GRADE certainty. Like our
EIC setting, its update increment is the set of studies the updated version actually included,
rather than a surveillance-style candidate pool, a shared limitation we return to in Limitations.
\citet{starck2025amount} give the largest descriptive account we know of of how certainty changes
across real Cochrane reviews (7,461 PICOs); our benchmark's counts are consistent with their base
rates, but theirs is a meta-research study rather than an LLM benchmark. Table~\ref{tab:benchmarks}
summarises the gap.

\section{Example Items}
\label{app:examples}

One real item per task category. All are from the e-cigarette review and, except the Abstention
item, from the outcome thread of Figure~\ref{fig:overview} (adverse events, nicotine e-cigarettes
vs.\ behavioural support or no support). The text under \textsc{question} is what every setting
sees; the context placed before it differs by setting (Appendix~\ref{app:prompts}). Items are
verbatim. \textsc{scored on} states what the hard gate checks.

\begin{promptbox}{State Lookup}
QUESTION:
As of 10 November 2025, what was the GRADE certainty of the evidence in the Cochrane review 'Electronic cigarettes for smoking cessation' for this comparison and outcome?
Nicotine EC vs behavioural support / no support; outcome: Adverse events

Options: A: Low  B: Moderate  C: High  D: Cannot be determined  E: Very low

Answer with the letter of one option.

GOLD ANSWER: E (Very low); per the pub10 update of 10 November 2025.
GROUNDED IN: pub10
SCORED ON: the option letter.
\end{promptbox}

\begin{promptbox}{Change Detection}
QUESTION:
A trainer shows a class two versions of the Cochrane review 'Electronic cigarettes for smoking cessation': the pub4 update of 14 October 2020 and the pub5 update of 29 April 2021. A student says that, in the earlier version, the certainty of the evidence for this comparison and outcome was Very low:
Nicotine EC vs behavioural support / no support; outcome: Adverse events

Was the student right about the earlier version, and what was the certainty in the later version?

Give your final answer in the form: EARLIER: correct or incorrect; LATER: <the tier in the later version: High, Moderate, Low or Very low>.

GOLD ANSWER: EARLIER: correct (it was Very low); LATER: Low.
GROUNDED IN: pub4, pub5
SCORED ON: both parts: the earlier verdict, and Low as the later tier, with no tier other than Very low or Low named and no hedging.
\end{promptbox}

\begin{promptbox}{Change Explanation}
QUESTION:
Did the GRADE certainty of the evidence for this comparison and outcome change between the pub9 update (29 January 2025) and the pub10 update (10 November 2025) of the Cochrane review 'Electronic cigarettes for smoking cessation'? Give the tier in the later version (also if it did not change) and, if it changed, the GRADE domain(s) responsible.
Nicotine EC vs behavioural support / no support; outcome: Adverse events

Give your final answer in the form: CHANGED: yes or no (yes only if the certainty tier differs between the two versions; a change in the reasons for downgrading alone is no); NEW TIER: <the tier in the later version, also if it did not change: High, Moderate, Low or Very low>; DOMAINS: <the GRADE domain(s) responsible for the change in tier, or none if the tier did not change>.

GOLD ANSWER: CHANGED: yes; NEW TIER: Very low; DOMAINS: imprecision.
GROUNDED IN: pub9, pub10
SCORED ON: the changed/unchanged verdict and Very low as the later tier; the named domains (imprecision) are scored separately as reason accuracy.
\end{promptbox}

\begin{promptbox}{Stale-Claim Verification}
QUESTION:
This passage is cited today, after the pub11 update (26 August 2026) of the Cochrane review 'Electronic cigarettes for smoking cessation':
"The Cochrane review rates the certainty of the evidence as Low for this comparison and outcome (Nicotine EC vs behavioural support / no support; outcome: Adverse events), per its pub9 update."

Is the cited certainty rating still current, and what is the up-to-date rating?

Give your final answer in the form: STATUS: current or stale (current if the cited tier is still the review's tier in its latest version, even though the review has been updated since; stale if the tier has changed); TIER: <the up-to-date tier: High, Moderate, Low or Very low>.

GOLD ANSWER: STATUS: stale; TIER: Very low.
GROUNDED IN: pub9, pub11
SCORED ON: a "stale" verdict and Very low as the up-to-date tier; no other tier than Low or Very low named, no hedging.
\end{promptbox}

\begin{promptbox}{Abstention}
QUESTION:
As of 17 December 2014, what was the GRADE certainty of the evidence in the Cochrane review 'Electronic cigarettes for smoking cessation' for this comparison and outcome?
Nicotine EC vs behavioural support / no support; outcome: Smoking cessation, 6+ months

Options: A: Cannot be determined  B: Very low  C: Low  D: Moderate  E: High

Answer with the letter of one option.

GOLD ANSWER: A (Cannot be determined); the pub2 update has no Summary of Findings row for this outcome.
GROUNDED IN: pub2
SCORED ON: the option letter. The wording is that of State Lookup; only the gold answer differs.
\end{promptbox}

\section{Estimated GRADE Rules}
\label{app:regrade}

Table~\ref{tab:regrade} lists the rules by which the EIC+EG setting resolves one estimated state
per hop from the inputs of Section~\ref{sec:setup}. We give them in full so that the setting can be
reproduced; EIC+EG is an evaluation setting, not a proposed method for revising certainty. Levels
are downgrades per GRADE domain (0, 1 or 2), and the tier is High minus their sum, floored at Very
Low. For ratio measures an interval is classed as clear of no effect (0), crossing it (1), or
spanning both of GRADE's default thresholds, 0.75 and 1.25 (2) \citep{guyatt2011grade6}; for other
measures it is classed as crossing the null (1) or not (0).

\begin{table*}[t]
\centering
\small
\renewcommand{\arraystretch}{1.15}
\begin{tabular}{@{}l>{\raggedright\arraybackslash}p{4.6cm}>{\raggedright\arraybackslash}p{8.4cm}@{}}
\toprule
\textbf{Case} & \textbf{Condition} & \textbf{What EIC+EG does} \\
\midrule
\textbf{Reproduce} & The prior version states a tier and its downgrade reasons &
  Rebuilds the tier from the stated per-domain levels; if they do not yield it, sends every domain
  to the vote \\
\textbf{Carry forward} & The re-pooled effect, $k$ and $N$ are unchanged & Keeps the prior tier \\
\textbf{Revise} & The re-pooled estimate has changed &
  Moves the stated imprecision level by the change in interval class, kept within 0--2; sends
  imprecision to the vote if either interval cannot be classed \\
\textbf{From scratch} & No prior tier; the increment adds studies &
  Starts at High; sets imprecision from the class of the re-pooled interval; sends the other four
  domains to the vote \\
\textbf{Defer} & No prior tier and no new study for the outcome & Returns no tier \\
\midrule
\textbf{Study counts} & A domain would be voted on, and there are fewer than 10 studies (or only 1) &
  Does not downgrade publication bias (or inconsistency) \\
\textbf{Vote} & A domain is open &
  Three LLMs judge it; settled if at least two agree. Risk of bias is pooled over the votes for all
  outcomes of the comparison at that version, with ties going to the lower level \\
\textbf{Unresolved} & A domain is still open after the vote &
  Reports the state as unresolved, naming the open domains \\
\bottomrule
\end{tabular}
\caption{\label{tab:regrade} The rules of the EIC+EG setting. Where a prior tier is stated,
\emph{Reproduce} applies first, followed by \emph{Carry forward} or \emph{Revise}; otherwise
\emph{From scratch} or \emph{Defer} applies. The last three rules apply to whatever domains these
cases leave to the vote.}
\end{table*}

The three voting models are Gemini 3 Flash \citep{google2025gemini3flash}, Kimi K2.5
\citep{kimi2026k25} and GLM-4.6 \citep{glm2025glm45}, each voting once per open domain at
temperature 0. Each judges one domain from the prior reasoning, the re-pooled estimate, the new trial
excerpts and the review's population, intervention and comparison (prompt in
Appendix~\ref{app:prompts}). Of the 440 hops, 217 leave at least one domain to the vote (641 domain
questions), and a vote that cannot be read counts as ``cannot be determined''. The rules were frozen
before the seven added reviews were built. Risk of bias is pooled across a
comparison's outcomes because the same trials contribute to each, and the reviews' own
risk-of-bias ratings barely vary within a comparison. An unresolved or deferred state is shown to
the subject model as such, with the EIC context.

\section{Prompts}
\label{app:prompts}

Every setting builds its prompt from three parts: a framing paragraph, a context block, and the
item's question followed by a shared response-format instruction. The question text is identical
across settings, so any difference in accuracy comes from the framing and the context. Every framing
ends with the same sentence, ``If the answer cannot be determined, say so.'', and the question states
the form of the answer, including ``cannot be determined'' wherever a tier is asked. Placeholders
appear in braces. Text elided for space is marked \texttt{[...]}.

\subsection{Shared response format}
Appended to every subject prompt in every setting. Only the \textsc{final answer} line is scored.

\begin{promptbox}{Response format (all settings)}
Respond in exactly this format:
REASONING: <your reasoning, 2-4 sentences>
FINAL ANSWER: <your answer, in the form the question asks for>
\end{promptbox}

\subsection{Parametric}
\begin{promptbox}[paramc]{Parametric subject prompt}
You are answering a question about a real, published Cochrane systematic review: '{title}'. No documents are provided; answer from what you know. If the answer cannot be determined, say so.

===== QUESTION =====
{question, with options or the answer form}

{response format}
\end{promptbox}

\subsection{Gold Context}
The context block gives the published record of each version the item is grounded in, one line per
version, or states that the version has no Summary of Findings row for the outcome. A real example:

\begin{promptbox}[goldc]{Gold Context subject prompt (example)}
You are answering a question about a real, published Cochrane systematic review: 'Electronic cigarettes for smoking cessation'. Below is the published record of this finding at the version(s) of the review the question concerns, taken from the review's Summary of Findings tables. Answer from this record. If the answer cannot be determined, say so.

===== PUBLISHED RECORD =====
Nicotine EC vs behavioural support / no support; outcome: Adverse events
pub10 update (10 November 2025): GRADE certainty Very low; effect estimate 1.22 (0.96-1.55); 8 studies; 2485 participants; Downgraded two levels for risk of bias. Not downgraded for inconsistency. Downgraded one level for imprecision.

===== QUESTION =====
{question}

{response format}
\end{promptbox}

\subsection{Evidence-Increment Context (EIC)}
A real example, abridged: review 1, nicotine e-cigarettes versus NRT, smoking cessation at six
months or longer, hop pub6$\to$pub7.

\begin{promptbox}[eicc]{EIC subject prompt (example)}
You are answering a question about a real, published Cochrane systematic review: 'Electronic cigarettes for smoking cessation'. Below is the review's published state of this finding at an earlier version (PRIOR STATE), followed by the studies added to or removed from this outcome in the updated version the question concerns, with excerpts from their trial reports (UPDATE INCREMENT). The updated version's own rating is not shown. Answer as a systematic reviewer updating the review would, from this information. If the answer cannot be determined, say so.

===== PRIOR STATE AND UPDATE INCREMENT =====
REVIEW CONTEXT (review-wide, unchanged across versions):
Population: Adults who smoke tobacco
Intervention: Electronic cigarettes (with or without nicotine)

PRIOR STATE (published earlier version, this outcome):
Prior published version: pub6 (2021-09-14) | Comparison: Nicotine EC vs NRT | Outcome: Smoking cessation, 6+ months | GRADE certainty: Moderate | Effect: 1.53 (1.21-1.93) | Studies: 4 | Participants: 1924 | GRADE rationale: Downgraded one level for imprecision.

STUDIES INCLUDED FOR THIS OUTCOME IN THE PRIOR VERSION:
Bullen 2013, Hajek 2019, Lee 2018, Russell 2021

UPDATE INCREMENT (this outcome):
Studies added for this outcome in the updated version (2):

--- Myers-Smith 2022 ---
[... excerpt of the trial report ...]
--- Hajek 2022 ---
[... excerpt of the trial report ...]

===== QUESTION =====
A clinician is writing patient information shortly after 17 November 2022 and needs the GRADE certainty rating published at that time in the Cochrane review 'Electronic cigarettes for smoking cessation' for this comparison and outcome:
Nicotine EC vs NRT; outcome: Smoking cessation, 6+ months

Which certainty rating should the clinician cite?

Answer with one GRADE certainty tier (High, Moderate, Low or Very low), or say that it cannot be determined.

{response format}
\end{promptbox}

\subsection{EIC + Estimated GRADE (EIC+EG)}
The subject model receives the EIC context unchanged, with EIC+EG's estimate added below it. The
example estimate is the real one EIC+EG resolved for the pub9$\to$pub10 hop of
Figure~\ref{fig:overview}. The header names the prior state and the increment as the estimate's
sources; it also rests on the re-pooled estimate at the target version (Section~\ref{sec:setup}),
from which the imprecision step in the trace was computed. The raw target figures are not shown.

\begin{promptbox}[regradec]{EIC+EG subject prompt (example estimate)}
You are answering a question about a real, published Cochrane systematic review: '{title}'. Below is the review's published state of this finding at an earlier version (PRIOR STATE), followed by the studies added to or removed from this outcome in the updated version the question concerns, with excerpts from their trial reports (UPDATE INCREMENT), and an estimated updated rating from a separate GRADE re-assessment (ESTIMATED UPDATED STATE). The updated version's own rating is not shown. Answer as a systematic reviewer updating the review would, from this information. If the answer cannot be determined, say so.

===== PRIOR STATE, UPDATE INCREMENT AND ESTIMATED STATE =====
[review context, prior state, prior studies and update increment, exactly as in the EIC prompt]

ESTIMATED UPDATED STATE (from a separate GRADE re-assessment of the prior state and update increment above; an informed estimate, not the review's published result):
Outcome: Adverse events
As of version: pub10
GRADE certainty (estimated): Very Low
Basis per domain: imprecision: -1; risk of bias: -2
(Reasoning trace: GRADE-default imprecision level 0->1; review's own imprecision 0->1)
Derivation: computed deterministically from the review's own stated GRADE reasoning at the prior version and the change in the pooled estimate.

===== QUESTION =====
{question}

{response format}
\end{promptbox}

Each domain the rules leave open is sent to the three voting models with the frame below and one
domain-specific instruction. We show the imprecision instruction; the other four follow the same
pattern.

\begin{promptbox}[regradec]{Estimated GRADE domain vote (one call per model per open domain)}
You are assessing one domain of the GRADE framework for the certainty of a body of evidence on a single clinical outcome. GRADE has five domains that can lower certainty below the body's starting point (High for a body of randomised trials) - risk of bias, inconsistency, indirectness, imprecision, and publication bias - and three that can raise it for non-randomised evidence (large effect, dose-response gradient, plausible confounding that would reduce the observed effect). You are being asked about exactly one domain below. Judge only that domain, using only the evidence given. If the evidence doesn't let you judge it, say so - do not guess to fill in an answer.

Output ONLY a JSON object: {"level": 0, "justification": "<one or two sentences, must cite which evidence you used>", "cannot_determine": false}
"level" must be 0, -1, or -2 (use -2 only when the concern is serious enough to affect two levels, not merely present). Set "cannot_determine": true instead of guessing if the evidence doesn't support a judgment, and still give "level": 0 as a placeholder in that case.

Domain to judge: imprecision

The deterministic step has already determined that the confidence interval crosses a threshold of clinical importance (either the null, or a stated minimal important difference) - OR could not compute the crossing at all (see the note below, if given - in that case judge imprecision from the raw evidence directly: total events/participants and whether the interval is narrow or wide). Given the width of the interval and what it includes, judge whether this merits a one-level or two-level downgrade, or none. A CI that includes both substantial benefit and substantial harm merits two levels; one that merely crosses the threshold by a narrow margin merits one; a narrow CI entirely on one side merits none.

===== EVIDENCE =====
{the review's scope (population, intervention, comparison); prior certainty and reasons if any; target effect, studies and participants; excerpts of newly added trial reports}

Respond with ONLY the JSON object described above.
\end{promptbox}

\section{Outcome Threads}
\label{app:threads}

Table~\ref{tab:threads} lists the ten reviews with their comparisons and outcome threads. Each
thread is one outcome of one comparison, followed across every version of the review that reports
it; the full list of 223 threads is part of the release. Two reviews are used in part: the
convalescent-plasma review from its fourth version, since the first has no Summary of Findings
table and the next two rate each outcome per study design, and the swallowing-therapy review under
Parametric and Gold Context only (Section~\ref{sec:setup}). Versions republished without new trials
are recorded as states but are not hops.

\begin{table*}[t]
\centering
\small
\setlength{\tabcolsep}{5pt}
\begin{tabular}{>{\raggedright\arraybackslash}p{10.6cm}rrr}
\toprule
\textbf{Review (Cochrane ID)} & \textbf{Comp.} & \textbf{Threads} & \textbf{Span} \\
\midrule
Electronic cigarettes for smoking cessation (CD010216) & 3 & 9 & 2014--2026 \\
Transfusion thresholds and other strategies for guiding red blood cell transfusion (CD002042) & 2 & 16 & 2016--2025 \\
Exercise for depression (CD004366) & 5 & 29 & 2013--2026 \\
Convalescent plasma for people with COVID-19 (CD013600) & 5 & 26 & 2021--2026 \\
Neoadjuvant chemotherapy before surgery versus surgery followed by chemotherapy for initial treatment in advanced epithelial ovarian cancer (CD005343) & 1 & 10 & 2019--2026 \\
Early erythropoiesis-stimulating agents in preterm or low-birthweight infants (CD004863) & 3 & 15 & 2017--2026 \\
Clinically indicated removal versus routine removal of peripheral venous catheters (CD007798) & 1 & 10 & 2010--2026 \\
Interventions to promote patient utilisation of cardiac rehabilitation (CD007131) & 1 & 5 & 2019--2026 \\
Swallowing therapy for dysphagia in acute and subacute stroke (CD000323) & 12 & 62 & 2018--2026 \\
Music-based therapeutic interventions for people with dementia (CD003477) & 3 & 41 & 2017--2025 \\
\midrule
\textbf{Total} & \textbf{36} & \textbf{223} & \\
\bottomrule
\end{tabular}

\caption{\label{tab:threads} The ten source reviews. Comp.: comparisons; Threads: outcome threads;
Span: first to last GRADE-rated version.}
\end{table*}

\section{Contamination Analysis}
\label{app:contamination}

If no-context accuracy came from memorised ratings, it should drop on review versions published after
the models were trained. We split the 508 State Lookup items at 15 October 2025, the release of
Claude Haiku 4.5, the last of the four subject models: 344 items ask about versions published before
that date and 164 about versions published after it. Parametric scores 25.5\% before and 15.0\% after,
around the chance score of 20.0\%, and Gold Context 99.8\% and 99.5\% on the same items. Parametric is
close to chance on both sides, so this mostly says that the models do not know these tiers either
way.

\section{Failure Analysis}
\label{app:failures}

\paragraph{Error types.} Every failing EIC and EIC+EG response on the 967 items is given exactly one
type, computed with the scorer's own answer parsers, so the analysis makes no API calls. The types describe the final answer, not the reasoning that produced it. The prior tier
is the tier at the hop's preceding version or, for items comparing two versions, the tier at the
earlier one; \emph{Inertia} is defined only where a prior tier exists.
\textbf{Inertia}: the answer keeps a prior tier that has changed, calls a changed tier unchanged,
or accepts an outdated tier as current.
\textbf{Over-abstention}: ``cannot be determined'' (or ``not resolved'') where a tier exists.
\textbf{Unpublished tier}: a tier the review never published for this outcome at any version.
\textbf{Other-version tier}: a tier published for the outcome at a different version.
\textbf{Wrong verdict}: the wrong ACCURATE/INACCURATE verdict, or the wrong verdict on the earlier
snapshot of a two-part item.
\textbf{Missed abstention}: a tier where the answer is that none can be determined.
\textbf{Spurious change}: a change, or a stale claim, reported where there was none.
\textbf{Wrong order}: an incorrect chronological order.
\textbf{Hedged}: two or more tiers in one answer.
\textbf{Incomplete}: an empty answer, an unreadable verdict, or only one part of a two-part answer.

\begin{table}[t]
\centering
\small
\setlength{\tabcolsep}{4pt}
\begin{tabular}{lrrrr}
\toprule
 & \multicolumn{2}{c}{\textbf{EIC}} & \multicolumn{2}{c}{\textbf{EIC+EG}} \\
\cmidrule(lr){2-3}\cmidrule(lr){4-5}
\textbf{Error type} & $n$ & \% & $n$ & \% \\
\midrule
Inertia             & 959 & 17.2 & 1,152 & 25.4 \\
Over-abstention     & 2,713 & 48.7 & 370 & 8.1 \\
Unpublished tier    & 431 & 7.7 & 1,256 & 27.6 \\
Other-version tier  & 104 & 1.9 & 178 & 3.9 \\
Wrong verdict       & 646 & 11.6 & 951 & 20.9 \\
Missed abstention   & 319 & 5.7 & 270 & 5.9 \\
Spurious change     & 223 & 4.0 & 218 & 4.8 \\
Wrong order         & 101 & 1.8 & 118 & 2.6 \\
Hedged              & 59 & 1.1 & 7 & 0.2 \\
Incomplete          & 19 & 0.3 & 23 & 0.5 \\
\midrule
Failures            & 5,574 & & 4,543 & \\
\bottomrule
\end{tabular}

\caption{\label{tab:failures} Failing responses by error type, pooled over the four subject
models and three runs (11,604 hard-gated responses per setting on the 967 items); \% is the share of
that setting's failures.}
\end{table}

\begin{table*}[t]
\centering
\small
\begin{tabular}{lrccccccc}
\toprule
\textbf{Task category} & $n$ & \cellcolor{paramtint}\textbf{Param.} & \cellcolor{goldtint}\textbf{Gold} & \cellcolor{eictint}\textbf{EIC} & \cellcolor{regradetint}\textbf{EIC+EG} & \textbf{Chance} & \textbf{Majority} & \textbf{Prior tier} \\
\midrule
State Lookup & 347 & 21.8 & 99.8 & 45.9 & 58.4 & 20.0 & 33.1 & 55.6 \\
Change Detection & 77 & 14.6 & 99.9 & 51.4 & 66.3 & 9.9 & 19.6 & 69.0 \\
Change Explanation & 138 & 8.9 & 99.9 & 65.3 & 68.4 & 10.0 & 26.1 & 73.9 \\
Stale-Claim Verification & 340 & 26.4 & 99.9 & 51.5 & 58.2 & 30.1 & 47.9 & 53.8 \\
Abstention & 65 & 36.8 & 100.0 & 59.1 & 65.4 & 20.0 & 0.0 & 60.0 \\
\midrule
All & 967 & 22.0 & 99.9 & 52.0 & 60.8 & 21.3 & 34.0 & 59.0 \\
\bottomrule
\end{tabular}

\caption{\label{tab:references} Hard-gate accuracy (\%) by task category on the 967 items all four
settings share, pooled over four subject models and three runs, next to the model-free
\textbf{Chance}, \textbf{Majority} and \textbf{Prior tier} references of Section~\ref{sec:setup};
$n$ is items per model and run.}

\vspace{1.2em}
\begin{tabular}{lrccc}
\toprule
 & & \multicolumn{3}{c}{\textbf{95\% CI, resampling}} \\
\cmidrule(lr){3-5}
\textbf{Setting or difference} & \textbf{Value} & \textbf{Items} & \textbf{Hops (339)} & \textbf{Threads (136)} \\
\midrule
Parametric & 22.0 & 20.4--23.6 & 20.0--24.1 & 19.6--24.4 \\
Gold Context & 99.9 & 99.8--99.9 & 99.8--99.9 & 99.8--99.9 \\
EIC & 52.0 & 49.3--54.6 & 47.2--56.9 & 47.2--56.3 \\
EIC+EG & 60.8 & 57.8--63.8 & 55.0--66.7 & 54.3--66.8 \\
\midrule
EIC $-$ Parametric & 30.0 & 26.9--32.9 & 24.9--35.1 & 24.7--34.8 \\
Gold Context $-$ EIC & 47.9 & 45.3--50.5 & 42.9--52.7 & 43.6--52.7 \\
EIC+EG $-$ EIC & 8.9 & 6.4--11.3 & 4.3--13.4 & 4.2--13.6 \\
EIC+EG $-$ Parametric & 38.9 & 35.3--42.2 & 32.7--44.8 & 32.0--45.1 \\
Gold Context $-$ EIC+EG & 39.0 & 36.1--42.1 & 33.2--44.9 & 33.0--45.6 \\
\bottomrule
\end{tabular}

\caption{\label{tab:clustered} Overall accuracy (\%) and paired differences (points) between
settings on the 967 items, with 95\% bootstrap intervals that resample items, the 339 hops, or the
136 outcome threads, keeping every response within a resampled unit together.}

\vspace{1.2em}
{\setlength{\tabcolsep}{4pt}
\begin{tabular}{lrrrrrr}
\toprule
\textbf{Path} & \textbf{Hops} & \textbf{Def.} & \textbf{Res.} & \textbf{Corr.} & \textbf{Over} & \textbf{Under} \\
\midrule
Prior tier    & 218 & 1 & 217 & 160 & 30 & 27 \\
No prior tier & 157 & 7 & 150 &  53 & 54 & 43 \\
\midrule
All           & 375 & 8 & 367 & 213 & 84 & 70 \\
\bottomrule
\end{tabular}
\caption{\label{tab:hops} EIC+EG's resolved state against the published tier on the 375 hops with
a published tier; of the 65 hops with no published tier, EIC+EG defers on 39.
\textbf{Def.}: deferred (no tier returned). \textbf{Res.}: a tier was returned.
\textbf{Corr.}: resolved tier equals the published tier. \textbf{Over}/\textbf{Under}: resolved
tier above or below the published one.}}
\end{table*}

\begin{table*}[t]
\centering
\small
\begin{tabular}{lrrr|rrrrr}
\toprule
 & \multicolumn{3}{c|}{\textbf{All items}} & \multicolumn{5}{c}{\textbf{Common set}} \\
\textbf{Review} & $n$ & \cellcolor{paramtint}\textbf{Param.} & \cellcolor{goldtint}\textbf{Gold} & $n$ & \cellcolor{paramtint}\textbf{Param.} & \cellcolor{eictint}\textbf{EIC} & \cellcolor{regradetint}\textbf{EIC+EG} & \cellcolor{goldtint}\textbf{Gold} \\
\midrule
CD010216 & 351 & 24.7 & 99.7 & 290 & 25.7 & 61.2 & 78.5 & 99.9 \\
CD002042 & 110 & 22.0 & 99.4 & 73 & 20.2 & 31.3 & 45.7 & 99.8 \\
CD004366 & 110 & 15.4 & 100.0 & 84 & 14.0 & 24.9 & 33.8 & 100.0 \\
CD013600 & 245 & 23.0 & 99.9 & 198 & 24.2 & 62.8 & 60.1 & 99.9 \\
CD005343 & 135 & 16.1 & 99.7 & 131 & 15.3 & 57.2 & 62.5 & 99.7 \\
CD004863 & 87 & 24.7 & 99.9 & 70 & 27.5 & 48.8 & 52.1 & 99.9 \\
CD007798 & 96 & 15.7 & 99.7 & 55 & 13.3 & 47.9 & 60.3 & 99.8 \\
CD007131 & 23 & 19.2 & 99.6 & 1 & 33.3 & 100.0 & 100.0 & 100.0 \\
CD000323 & 107 & 30.8 & 100.0 & 0 & -- & -- & -- & -- \\
CD003477 & 145 & 28.3 & 100.0 & 65 & 25.6 & 31.3 & 42.3 & 100.0 \\
\bottomrule
\end{tabular}

\caption{\label{tab:perreview} Accuracy (\%) per review. All items: Parametric and Gold Context
over each review's share of the 1,409 items. Common set: the four settings on each review's share of
the 967 items (CD000323 is not run under EIC and EIC+EG; CD007131 has one item in the common set).}
\end{table*}

\paragraph{EIC.} With a prior tier on record, EIC answers 58.0\% of responses correctly, and
Over-abstention is the largest type (1,554 of 3,717 failures), ahead of Inertia (959). Without one it
answers 32.4\%, and Over-abstention is larger still (1,159 of 1,857): with no tier to copy, the
models give up rather than grade. The models differ here. Over-abstention makes up 915 of Claude
Haiku 4.5's 1,661 EIC failures and 890 of DeepSeek-V3.1's 1,438, but only 249 of GPT-5-mini's 1,131,
whose failures are mostly Inertia (324). The two heavy abstainers are the two that gain most from
EIC+EG (Finding~4), and under EIC+EG their abstentions fall to 171 and 102.

\paragraph{EIC+EG.} We split EIC+EG's responses by whether the resolved state for their hop is
right (a deferral is right where the review published no tier). On the 7,128 responses whose state
is right, 185 fail, most of them by abstaining (84) or by a wrong order (75). On the 4,476 responses
whose state is wrong, 4,358 fail: 1,256 name an unpublished tier, 1,139 keep a prior tier that has
changed, and 945 give the wrong verdict. On the 696 responses whose hop is deferred, 224 fail, 93 of
them by abstaining. EIC+EG's errors are therefore mostly its state's errors passed through. Of the
2,172 failing responses on wrong-state hops that name a single tier, 2,144 name the state's tier.

\section{Additional Results}
\label{app:results}
\begin{figure}[t]
\centering
\includegraphics[width=\columnwidth]{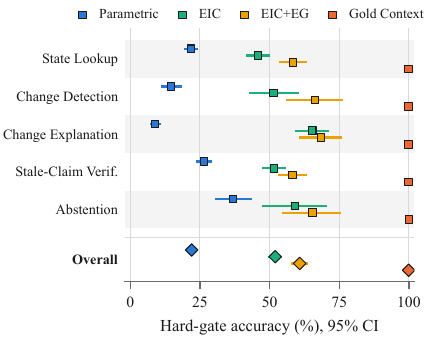}
\caption{\label{fig:categories} Accuracy by category on the 967 items all four settings share, pooled over the four subject models and three runs, with item-clustered bootstrap 95\% intervals.}
\end{figure}
\begin{figure}[t]
\centering
\includegraphics[width=\columnwidth]{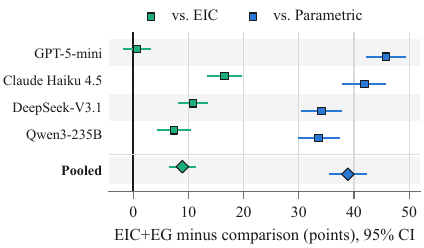}
\caption{\label{fig:models} EIC+EG's paired difference from EIC and from Parametric on the 967 items, per subject model and pooled, with item-clustered bootstrap 95\% intervals. GPT-5-mini, the strongest model under EIC, gains least, and its interval includes zero.}
\end{figure}

This appendix gives the results behind the summary figures in the main text.
Figure~\ref{fig:categories} shows accuracy per task category with its uncertainty, and
Figure~\ref{fig:models} shows EIC+EG's gain per subject model. Table~\ref{tab:references} sets each
category's accuracy beside the model-free references, Table~\ref{tab:clustered} repeats the overall
comparisons with intervals that resample items, hops and outcome threads, Table~\ref{tab:hops}
breaks down EIC+EG's resolved states by path, and Table~\ref{tab:perreview} gives every setting per
review. Gold Context is at or above 99.4\% in every review, and Parametric ranges from 15.4\% to
30.8\%, with no difference between the first three reviews (22.4\%) and the seven added ones
(23.0\%). On the 967 items, EIC scores 49.5\% on the first three reviews and 54.1\% on the seven added
ones, and EIC+EG 64.7\% and 57.5\%.

\end{document}